\documentclass[letterpaper,10pt,conference]{ieeeconf}
\IEEEoverridecommandlockouts
\usepackage{amsmath,amssymb}
\usepackage[OT1]{fontenc}%
\usepackage{graphicx}
\usepackage{booktabs}
\usepackage{array}
\usepackage[nocompress]{cite}%
\usepackage{xcolor}
\usepackage{colortbl}%
\usepackage{capt-of}
\usepackage{flafter}%
\usepackage{tikz}
\usetikzlibrary{positioning,arrows.meta,calc}
\usepackage[hidelinks]{hyperref}

\newcommand{\rStaticK}{7}%
\newcommand{\rStaticN}{40}%
\newcommand{\eStaticK}{22}%
\newcommand{\vAllN}{120}%
\newcommand{\rollHigh}{10}%
\newcommand{\tOneStaticTipMed}{4.3}%
\newcommand{\tTwoStaticLatMed}{2.9}%
\newcommand{\tTwoVStopRollBound}{0.6}%
\newcommand{\tOneTAuc}{0.92}%
\newcommand{\simEFracOne}{5}%
\newcommand{\simEFracTwo}{12}%
\newcommand{\simTipTwo}{6.4}%
\newcommand{\simECorrLo}{11}%
\newcommand{\simECorrHi}{13}%
\newcommand{\simTwoEFracMax}{6}%
\newcommand{\tOnePertVTipMax}{69}%
\newcommand{\tTwoPertVRollMax}{28}%
\newcommand{\tOnePertTipTimes}{25}%
\newcommand{\renderMsPi}{137}%
\newcommand{\renderMsAct}{194}%
\newcommand{\pinTipDist}{184}%
\newcommand{\hexRollTol}{16}%
\newcommand{\grTiltRange}{30}%
\newcommand{\grLatRange}{4}%
\newcommand{\grAxRange}{3}%
\newcommand{\estTipErrBound}{0.07}%
\newcommand{\estRollErr}{0.06}%
\newcommand{\pinTipPerDeg}{3.2}%
\newcommand{\simLevelN}{100}%
\newcommand{\simZeroN}{200}%
\newcommand{\simMaxTilt}{45}%
\newcommand{\simOneVMouthNear}{0.2}%
\newcommand{\vAllPct}{90.8}%
\newcommand{\actAllPct}{91.7}%
\newcommand{\vStaticPct}{95}%
\newcommand{\eStaticPct}{55}%
\newcommand{\tStaticPct}{47.5}%
\newcommand{\rStaticPct}{17.5}%
\newcommand{\vPertPct}{88.8}%
\newcommand{\actStaticEPct}{20}%
\newcommand{\actPertPct}{87.5}%
\newcommand{\piPertPinPct}{90}%
\newcommand{\simOneVPct}{99.8}%
\newcommand{\simAblVPct}{99.8}%
\newcommand{\simGrUniformPct}{98}%
\newcommand{\simGrFortyPct}{72}%
\newcommand{\simGrFortyFivePct}{34}%
\newcommand{\simOneVMaxTiltPct}{99}%
\newcommand{\simMechEReachTenPct}{90}%
\newcommand{\simMechEReachFifteenPct}{71}%
\newcommand{\simMechEReachTwentyPct}{61}%

\newcommand{\Gn}{G_{\mathrm{nom}}}
\newcommand{\Gh}{\hat{G}}
\newcommand{\Sh}{\hat{S}}
\newcommand{\Cw}{C}
\newcommand{\Tv}{X^{v}}

\begin{document}
\bstctlcite{IEEEexample:BSTcontrol}%

\title{Virtual Hand: Test-Time Grasp Canonicalization for Sim-Trained VLAs in Precision Insertion}

\author{Kai Pei$^{1}$, Jiaqi Shan$^{2}$, Boyu Yang$^{1}$, Chencheng Wu$^{1}$,\\
Siqi Zhang$^{1}$, Jiakang Wang$^{1}$, Qiufeng Wang$^{1}$, and Yaran Chen$^{1,*}$%
\thanks{This work has been submitted to the IEEE for possible publication. Copyright may be transferred without notice, after which this version may no longer be accessible.}%
\thanks{$^{1}$Xi'an Jiaotong-Liverpool University, Suzhou, China. $^{2}$University of New South Wales, Sydney, Australia. $^{*}$Corresponding author: Yaran Chen.}}

\maketitle

\begin{abstract}
Simulation offers scalable demonstrations for precision insertion, but vision-language-action (VLA) policies fine-tuned on
them face two sim-to-real gaps, namely an appearance gap and an in-hand offset that long parts amplify until insertion
fails. An intuitive fix rotates the gripper to align the part with the socket. However, it fails even in simulation, since
the rotated gripper is out-of-distribution. Grasp randomization requires new training data and retraining, and in
simulation its success drops to \simGrFortyFivePct\% at a \simMaxTilt$^\circ$ in-hand tilt, beyond the randomized range.
We propose Virtual Hand, which requires neither. As in twin-mediated observation, a digital twin reconstructed from
estimated poses replaces camera images, bypassing the appearance gap. The real gripper is rotated to align the part, while
the twin re-renders the arm in the nominal grasp of the demonstrations and maps its actions back to the real arm, so that
any grasp appears in-distribution to the policy. In simulation, it succeeds in \simOneVMaxTiltPct\% of episodes at
\simMaxTilt$^\circ$. On two real tasks with 2.5\,mm radial clearance, it succeeds in \vAllPct\% of \vAllN{} episodes, and
with unperturbed grasps it raises $\pi_{0.5}$ from \rStaticPct\% with camera images to \vStaticPct\%.
\end{abstract}


\begin{figure*}[t]
\centering
\includegraphics[width=\textwidth]{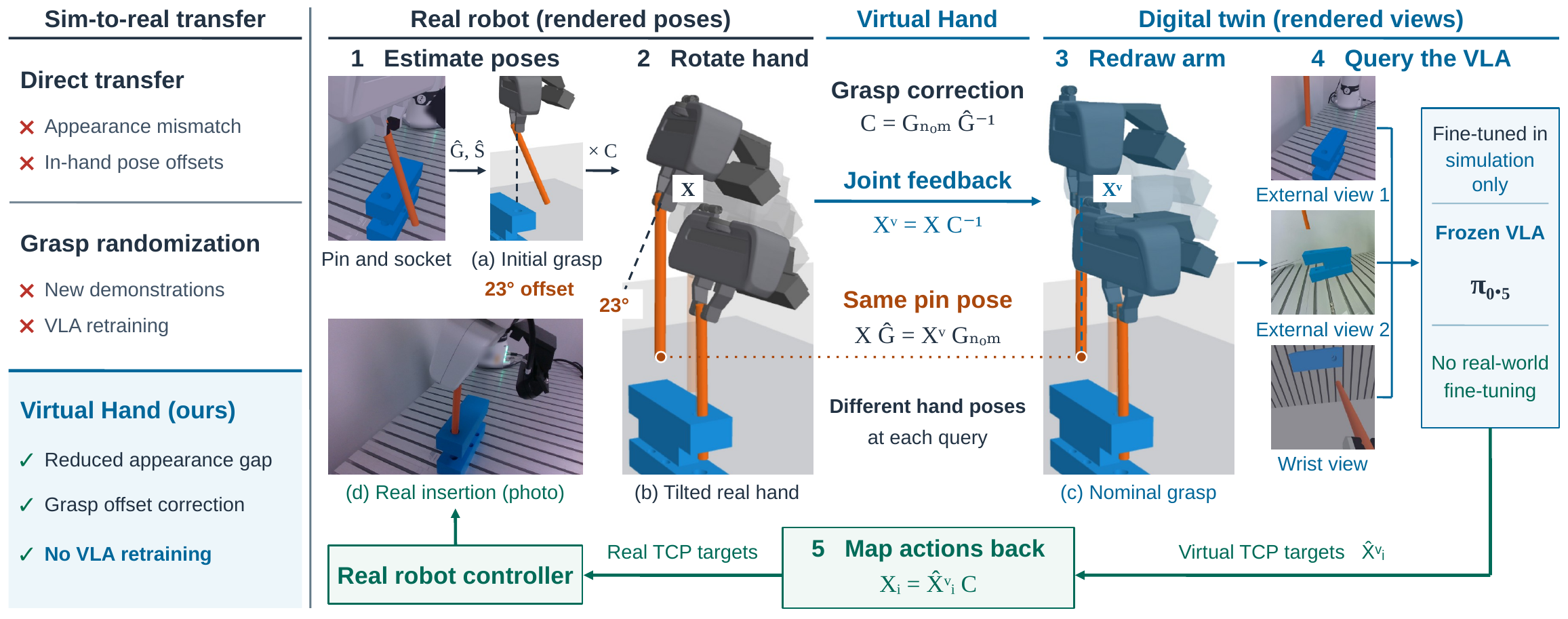}
\caption{The virtual hand on one real episode (pin, $+20^\circ$ commanded tilt; angles from the estimate). Left:
what direct transfer and grasp randomization lack and what the virtual hand provides. All images are twin renders except
the photo (d); the hand in ``Pin and socket'' and the socket in (a) are placed for illustration, robot labels are blurred,
and dashed lines show the hand axis. (1)~From photographs, the estimator returns the grasp $\Gh$ and the socket pose $\Sh$;
the part is held with an in-hand offset (a). (2)~Turning the real hand by \mbox{$\Cw=\Gn\Gh^{-1}$} stands the pin as at a
training start (b), but the tilted hand is out of distribution. (3)~From the measured joints, the twin redraws the arm at
the virtual TCP $\Tv=X\Cw^{-1}$, at the nominal grasp (c); the pin is not moved, $X\Gh=\Tv\Gn$ (dotted), so only the hand
differs. (4)~The sim-trained $\pi_{0.5}$ sees only the twin's three views and returns targets $\hat X^v_i$ for the virtual
TCP. (5)~They are mapped back to the real TCP, $X_i=\hat X^v_i\Cw$, and the real robot inserts the pin (d). (b), (c)
overlay the hand at four policy queries; the first and last are opaque.}\label{fig:framework}
\end{figure*}

\section{Introduction}
Simulation offers privileged state and accurate contact for insertion~\cite{narang2022factory,tang2023industreal,tang2024automate},
so a scripted expert can generate unlimited, precise demonstrations, on which vision-language-action (VLA) policies such as
$\pi_{0.5}$~\cite{black2024pi0,black2025pi05} can be fine-tuned for precision insertion. Deploying such a policy on a real
robot meets two sim-to-real gaps. The first is the appearance gap between renders and camera images. It is usually
narrowed in training: domain randomization varies the lighting, textures, background and camera poses of the renders so
that camera images appear as one more variation~\cite{tobin2017domain,sun2026rebar}, and photoreal rendering reproduces
the real scene from a scan~\cite{qureshi2024splatsim}. Both require regenerating the data and retraining the policy, and a
residual gap remains, since the policy still sees camera images at test time: success drops when the background
changes~\cite{sun2026rebar}, and the renders lack real shadows and reflections~\cite{qureshi2024splatsim}. On our two
insertion tasks with unperturbed grasps, $\pi_{0.5}$ fine-tuned on renders with randomized lighting and colour succeeded
in \rStaticK{} of \rStaticN{} episodes with camera images, and in up to \eStaticK{} when they were replaced by renders of a
digital twin, as in twin-mediated observation~\cite{abouchakra2025realissim}. The twin, however, draws the held part where
it is.

This brings the second gap, the in-hand offset: the demonstrations always hold the part at one nominal grasp, but every
real grasp leaves it slightly elsewhere, and a long part amplifies the offset at its tip. In our pin task, an in-hand tilt
of 1$^\circ$ moves the tip \pinTipPerDeg\,mm, more than the 2.5\,mm radial clearance. An intuitive correction turns the gripper by the estimated in-hand
offset, so that the part stands as in the demonstrations, and maps the policy's actions to the turned gripper. For a policy
that acts on poses, this is a tool-frame update~\cite{hagelskjaer2022inhand,sun2025poseguided}. For an image-based VLA
policy, it fails in every episode, even in simulation where the offset is known exactly (Table~\ref{tab:sim_ablation}).
The policy aims mainly the gripper, not the part: with one grasp in all demonstrations, the gripper and the part always
reach the socket together, and the policy cannot tell them apart, a form of causal confusion~\cite{dehaan2019causal}. Without the turn, the
policy therefore corrects only a small part of the offset even when the images show it faithfully (Fig.~\ref{fig:mech}).
With the turn, only the actions are mapped, and the images show a turned gripper, never seen in the demonstrations;
closing the loop on them, the policy aims the gripper at the socket again and undoes the turn. Alternatively, the policy
can be trained with randomized grasps~\cite{diaz2025auginsert,sun2026rebar,bronars2026blind}. This needs randomized
training data and retraining for every task, and the robustness has been shown only within the randomized range. In our
tests, with the same training budget, the retrained $\pi_{0.5}$ aims less precisely even at the nominal grasp, and beyond
the randomized range its success drops: trained with in-hand tilts within $\pm\grTiltRange^\circ$, it succeeded in
\simGrFortyFivePct\% of the simulated episodes at \simMaxTilt$^\circ$.

Instead of adapting the policy to every grasp, we make every grasp look nominal to it and propose the \emph{virtual
hand} (Fig.~\ref{fig:framework}). It alters the policy's input images and output actions at test time, so the policy is
not retrained and needs no new demonstrations. It builds on twin-mediated observation, with a twin driven by the measured
joints and the estimated part and socket poses. The real gripper is turned by the estimated offset as in the intuitive
correction, but the twin redraws the arm as if it held the part at the nominal grasp, so the policy does not see the
turn. The policy acts on the redrawn arm, and its actions are mapped to the real gripper, so that the part follows the
trajectory the policy plans for a nominally held part.

Our contributions are:
\begin{enumerate}
\item The finding that an image policy trained with one nominal grasp aims mainly the gripper, not the part, so that the
  intuitive correction of turning the gripper fails (Fig.~\ref{fig:mech}, Table~\ref{tab:sim_ablation}).
\item The virtual hand, a test-time grasp canonicalization that, on top of twin-mediated observation, redraws the arm
  so that a policy trained only at the nominal grasp, and not retrained, inserts parts with an in-hand offset. With
  exact grasp estimates, every rigid grasp gives the same commanded part trajectory.
\item An evaluation in simulation and on a real robot. On the simulated pin task, the virtual hand succeeded in
  \simOneVPct\% of the episodes with in-hand tilts up to \simMaxTilt$^\circ$. On two real tasks with 2.5\,mm radial
  clearance, it succeeded in \vAllPct\% of the episodes with $\pi_{0.5}$ and, with unperturbed grasps, raised the success
  from \rStaticPct\% with camera images to \vStaticPct\%. It works as well with ACT~\cite{zhao2023act} on the pin task.
\end{enumerate}

\section{Related Work}
\textbf{In-hand pose and sim-to-real insertion.} Sim-to-real insertion policies act on estimated poses but do not
observe the part in the gripper, and in-hand slip is among their main real failures~\cite{tang2023industreal,tang2024automate}.
For pose-based methods, a grasp change is a tool-frame update~\cite{hagelskjaer2022inhand,sun2025poseguided}, and a state
policy can be reused behind a learned estimator~\cite{shcherba2026estimate}; both need a policy that acts on poses.
Randomizing the grasp in training makes visual-force~\cite{diaz2025auginsert}, image~\cite{sun2026rebar} and
proprioceptive~\cite{bronars2026blind} insertion policies robust within the randomized range, but each task is trained
anew. Force feedback helps with socket errors of a few millimetres~\cite{noseworthy2024forge}, and touch needs tactile
sensors~\cite{bauza2023tac2pose}.

\textbf{Twin-mediated and canonical observation.} Mapping real observations into the simulator's domain is an old route
across the reality gap: RCAN translates camera images into canonical renders, with artifacts~\cite{james2019rcan}.
Real-is-Sim lets the policy observe only a Gaussian-splat twin synchronized from camera
images~\cite{abouchakra2025realissim}; it needs a scan of each scene and was shown on planar pushing. SpatialHarness
renders a held object at its estimated pose as extra views for frozen multimodal models~\cite{wang2026spatialharness}.
These methods draw the scene as it is, so a held part appears at its real offset. Mirage changes both the images and the
actions of an unchanged policy at test time, cross-painting the training robot over a new one~\cite{chen2024mirage}; it
aligns at the end-effector, which under a grasp change leaves the part offset, as in our estimated twin, whereas the
virtual hand aligns the drawn arm at the part. Sim-to-real VLA work scales randomized simulated data, so far for
pick-and-place~\cite{deshpande2026molmobot}.

\section{Method}
\begin{figure}[t]
\centering
\input{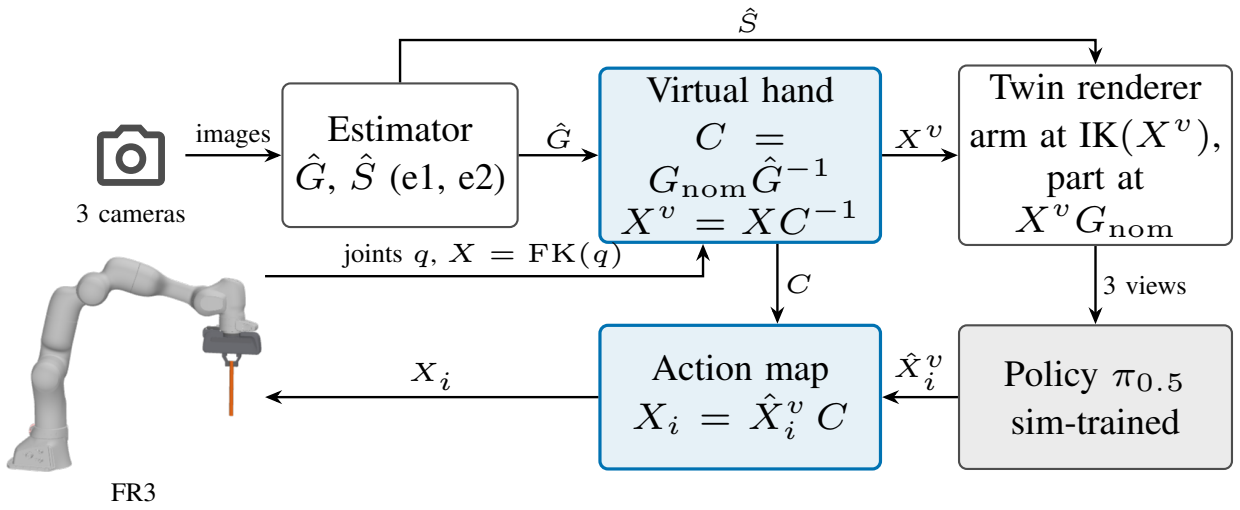}
\caption{Method overview. The policy sees only renders of a twin driven by the measured joints and the estimated grasp
and socket. Blue: the two additions of the virtual hand.}
\label{fig:system}
\end{figure}

\begin{table}[t]
\centering
\caption{Notation. Poses in $SE(3)$, base frame unless stated otherwise.}
\label{tab:notation}
\footnotesize
\setlength{\tabcolsep}{3pt}
\renewcommand{\arraystretch}{1.12}
\begin{tabular}{@{}>{\raggedright\arraybackslash}p{0.25\columnwidth}>{\raggedright\arraybackslash}p{0.72\columnwidth}@{}}
\toprule
$q$, $X=\mathrm{FK}(q)$ & measured joints, TCP pose from forward kinematics \\
$G$, $\Gn$ & grasp (part pose in the TCP frame), nominal grasp \\
$\Gh$, $\Sh$ & estimated grasp and socket: e1 at the first start, e2 where the policy starts \\
$\Cw=\Gn\Gh^{-1}$ & grasp correction (from e1, then from e2) \\
$\Tv=X\Cw^{-1}$ & virtual TCP, holding the part at $\Gn$ at its estimated pose \\
$X_0$ & policy start, drawn as in training relative to $\Sh$ (with the virtual hand: of the virtual TCP) \\
$\hat X^v_i$, $X_i=\hat X^v_i\Cw$ & $i$-th target of the virtual TCP, of the real TCP \\
$L$, $\theta$ & tip distance from the pads, in-hand tilt about $y$ \\
\bottomrule
\end{tabular}
\end{table}
We consider a robot that inserts a rigidly grasped part into a socket. Poses are in $SE(3)$ and in the robot base frame
unless stated otherwise, and Table~\ref{tab:notation} lists the symbols. Let $q$ be the measured joints and
$X=\mathrm{FK}(q)$ the pose of the tool centre point (TCP) from forward kinematics. The TCP lies at the centre of the
gripper pads, with $y$ along the closing axis, $z$ along the flange axis and $x$ normal to both. The grasp $G\in SE(3)$ is
the pose of the part in the TCP frame, so the part is at $XG$ in the base frame. The policy $\pi$ receives three RGB views and a language
prompt and returns a chunk of TCP targets relative to the TCP at query time.

All training data come from a scripted expert in simulation that holds the part at the nominal grasp $G=\Gn$. On the robot, the part is picked up by a hand-off
(Sec.~\ref{sec:setup}), so $G$ differs from $\Gn$ by an in-hand offset. The tip offset is the lateral distance of the part
tip from the TCP $z$ axis, where the nominal grasp puts it: a tilt $\theta$ about the closing axis gives a tip at distance
$L$ from the pads an offset of $L\sin\theta$, with $L=\pinTipDist$\,mm for our pin. Given estimates $\Gh$ of the grasp and
$\Sh$ of the socket pose and a trained $\pi$, the goal is to insert the part for any $G$ without retraining $\pi$
(Fig.~\ref{fig:system}).

\subsection{Twin Observation and Training}\label{sec:twin}
Following twin-mediated observation~\cite{abouchakra2025realissim}, the twin (Fig.~\ref{fig:system}) is a kinematic
renderer that draws the arm at the measured joints, the part at
$X\Gh$, the socket at $\Sh$ and the fingers at the held width. It renders the views of two static cameras and
the wrist camera at $224\times224$, and the policy receives these renders instead of camera images. Contact happens only
on the real arm.

For each task, the scripted expert sees the true part and socket poses and generates demonstrations in a MuJoCo
simulation~\cite{todorov2012mujoco,zhu2020robosuite}. It approaches the hole axis, descends, and lifts and re-approaches
when blocked. Executed actions carry correlated noise while the labels stay clean, and some episodes start the descent off
the axis so that the data contain recoveries. Socket placement, start pose and appearance are randomized. Each data set has about 130k frames at 10\,Hz.

Training renders composite the rendered foreground, with colours fitted to camera images, over photographs of the empty
cell. Lighting, colour, gain, blur, noise and JPEG quality are randomized per frame, and the deployed twin uses the middle
value of each. We fine-tune $\pi_{0.5}$~\cite{black2025pi05} from the base weights with LoRA~\cite{hu2021lora} using
openpi~\cite{openpi2025}, with the same recipe for every task: 30k steps, batch 32 and action chunks of 10 TCP targets.
Each target is the componentwise offset of its base-frame position and rotation vector from those of the TCP at query time. As in openpi's LIBERO configuration, we disable the discretized state tokens of
$\pi_{0.5}$, so the network has no state input. The TCP enters only as the reference frame of the relative actions,
and the policy can see the grasp only in the images.

\subsection{Grasp and Socket Estimator}\label{sec:est}
A keypoint network with a DINOv2-small backbone~\cite{oquab2023dinov2} predicts per-view heatmaps of keypoints on the part
and the socket in the three camera images. A multi-view geometric solve with the calibrated cameras returns the part's tip
and axis, the hex's roll and the socket's position and yaw. The pin is axisymmetric, so its roll is taken from the TCP's
$x$ axis, and $\Gh$ follows from the part pose and the TCP pose of the measured joints. The network is trained per task on
36k rendered states with the same appearance as the policy data. On 4000 rendered test states, the median tip error
perpendicular to the axis is below \estTipErrBound\,mm for every task, and the median roll error of the hex shaft is
\estRollErr$^\circ$. On the robot, one estimate averages five photographs.

\subsection{Virtual Hand}\label{sec:vh}
Drawing the estimated grasp leaves most of the offset uncorrected (Sec.~\ref{sec:mech}), and turning the real gripper
alone shows the policy a tilted gripper, out of its training distribution, and fails (Table~\ref{tab:sim_ablation}). The
virtual hand therefore keeps the real gripper turned but shows the policy the part at its estimated pose, held at the
nominal grasp (Fig.~\ref{fig:framework}), by two coupled maps: the arm is redrawn at a virtual TCP, and the policy's
actions are mapped back to the real arm.

\subsubsection{Virtual TCP Construction} Given $\Gh$, define the grasp correction $\Cw$, which turns the estimated grasp
into the nominal one, and the virtual TCP $\Tv$, at which the nominal grasp would hold the part where it is:
\begin{equation}
\Cw=\Gn\Gh^{-1},\qquad \Tv=X\,\Cw^{-1},\qquad \Tv\Gn=X\Gh .
\label{eq:cw}
\end{equation}
Since $X=\Tv\Cw$, the real TCP is the virtual TCP turned by $\Cw$, and both hold the part at $X\Gh=\Tv\Gn$. At every
query, the twin draws the arm at the inverse kinematics solution $\mathrm{IK}(\Tv)$, the part at $X\Gh$ and
the socket at $\Sh$. The image thus shows a nominally held part at its real pose.

\subsubsection{Action Mapping} The policy's targets are expressed relative to $\Tv$, and the action map sends the
resulting virtual targets $\hat X^v_i$ to the real arm:
\begin{equation}
X_i=\hat X^v_i\,\Cw, \qquad X_iG=\hat X^v_i\,\Gn\,\Gh^{-1}G .
\label{eq:act}
\end{equation}
If $\Gh=G$, the part follows $\hat X^v_i\Gn$, which is exactly the part motion the policy commands for a nominally held
part.

\subsubsection{Grasp Equivariance} With exact estimates, the rendered images and the reference frame $\Tv=X\Gh\Gn^{-1}$ depend only on
the part's trajectory $X\Gh$ and on the socket, not on the grasp. The virtual arm's redundant joints do not depend on the
grasp either, because its IK starts from the training start configuration and is then seeded with its previous solution.
The virtual targets are therefore the same for any grasp that moves the part along the same trajectory. By \eqref{eq:act}, for two such grasps $G$ and $G'$ the real commands satisfy $X_i(G')=X_i(G)\,G\,G'^{-1}$, a right multiplication by the
grasp change that keeps the commanded trajectory of the part fixed. The wrist camera is rendered from the virtual arm's wrist,
so all three views agree.

\subsubsection{Initialization and Execution} The policy was trained from start poses $X_0$ of the hand, not of the part. The grasp and socket
are first estimated at a first start, drawn for the socket's last known pose (e1). We then draw $X_0$ from the training
distribution relative to $\Sh$. The real arm moves to $X_0\Cw$, with $\Cw$ from e1, so that the virtual TCP starts at
$X_0$ with the part at $X_0\Gn$, a training start. This move is checked for collisions with the part at $\Gh$, and the IK
of the virtual arm is seeded with the training start configuration. The grasp and socket are estimated again at the
virtual start (e2) and used for the rest of the episode, so the virtual TCP starts at $X_0$ only up to the change between
the two estimates.
The policy runs on a 10\,Hz clock and is queried every five frames. Each chunk is interpolated to
20\,Hz, mapped to the real TCP by \eqref{eq:act} and converted to joint waypoints by IK, and each new chunk preempts the
previous one.

\section{Experiments}
We evaluate the virtual hand on a real robot and in simulation. We ask three questions. \textbf{Q1:} Does the twin reduce the appearance gap (Sec.~\ref{sec:real})? \textbf{Q2:}
Does the policy act on the in-hand offset it is shown (Sec.~\ref{sec:mech})? \textbf{Q3:} Does the virtual hand
recover the in-hand offset, and how does it compare with grasp randomization (Secs.~\ref{sec:realvh} and~\ref{sec:sim})?

\subsection{Setup}\label{sec:setup}
\begin{figure}[t]
\centering
\includegraphics[width=\columnwidth]{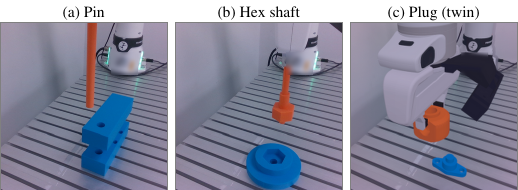}
\caption{Tasks 1--3 in a static camera view (real photos for tasks 1 and 2, robot labels blurred; a twin render for task 3). (a)~The pin
enters the bore of the first of two blocks. (b)~The hex shaft enters a hex recess, so its roll must match as well.
(c)~The plug enters the bore of its socket.}
\label{fig:tasks}
\end{figure}

\textbf{Tasks, policies and conditions.} Three AutoMate assemblies~\cite{tang2024automate}, scaled up and 3D-printed with a
radial clearance of 2.5\,mm, define the pin, hex and plug tasks (tasks 1--3, Fig.~\ref{fig:tasks}), and the plug task runs in simulation
only. The policy is $\pi_{0.5}$~\cite{black2025pi05}, fine-tuned for each task, and ACT~\cite{zhao2023act}, a transformer
policy with no pretraining beyond its ImageNet backbone, is a second policy for the pin task. Like $\pi_{0.5}$, ACT
predicts chunks of 10 TCP targets relative to the TCP at query time and has no state input. For a given task and policy,
all conditions use the same checkpoint. R, T and E differ only in what the policy sees: real camera images (R) or
renders of a digital twin~\cite{abouchakra2025realissim}. The nominal twin (T) draws the part at the nominal grasp and so
carries no in-hand information, and the estimated twin (E) draws it at its estimated pose. The virtual hand (V,
Sec.~\ref{sec:vh}) does the same, but redraws the arm as if it held the part with the nominal grasp and maps the policy's
actions to the real arm. The twin renders in a median of \renderMsPi{}\,ms per query in the $\pi_{0.5}$ sessions and \renderMsAct{}\,ms in the
ACT sessions, including the virtual arm's IK. Rendering
plus inference is too slow for the 10\,Hz clock at full speed, so all real episodes run that clock at half speed.

\textbf{Hand-off, success and mouth error.} On the robot (a Franka FR3), each episode begins with a hand-off: the robot
grasps the part standing in the socket and lifts it out. The hex section fits its recess only within
$\pm\hexRollTol^\circ$ of the socket yaw. The episode succeeds when the pin tip passes through the first hole of its
socket, or when the hex section is 10\,mm inside its recess. In simulation it succeeds when the part is fully seated in
its bore, with the hex section in its recess, and the mouth error is the horizontal distance of the part tip from the
socket axis when the tip first comes within 2\,mm of the socket top. The fraction of the tip offset removed is
$1-{}$mouth error$/$tip offset.

\subsection{Real Robot: Does the Twin Reduce the Appearance Gap?}\label{sec:real}
\begin{table}[t]
\centering
\caption{Real-robot success rate with the unperturbed grasp.}
\label{tab:real}
\footnotesize
\setlength{\tabcolsep}{6pt}
\begin{tabular}{lcc}
\toprule
 & Pin & Hex \\
\midrule
R + $\pi_{0.5}$ & 0\% & 35\% \\
T + $\pi_{0.5}$ & 60\% & 35\% \\
E + $\pi_{0.5}$ & 40\% & 70\% \\
\rowcolor[gray]{0.88}\textbf{V + {\boldmath$\pi_{0.5}$} (ours)} & \textbf{100\%} & \textbf{90\%} \\
\midrule
R + ACT & 0\% & -- \\
E + ACT & 20\% & -- \\
\rowcolor[gray]{0.88}\textbf{V + ACT (ours)} & \textbf{100\%} & -- \\
\bottomrule
\end{tabular}
\par\vspace{3pt}\parbox{\columnwidth}{\footnotesize R: real images, T: nominal twin, E: estimated twin, V: virtual hand. Each cell has 20 episodes, two at each of ten socket placements; ACT ran only on the pin task, without T. By the estimates, the unperturbed grasps left the part a median of \tOneStaticTipMed\,mm (pin tip) and \tTwoStaticLatMed\,mm (hex) off the nominal grasp.}
\end{table}

For Q1, the $\pi_{0.5}$ policy succeeded more often with the estimated twin than with real camera images on both
tasks (Table~\ref{tab:real}, rows R, T and E). In the unperturbed episodes, where the hand-off was commanded at the
nominal grasp, it succeeded in \eStaticPct\% of them with the estimated twin and in \tStaticPct\% with the nominal
twin, against \rStaticPct\% with real images.

With either twin, however, the policy still failed in about half of the episodes, and on the pin task the nominal twin's
failures follow the in-hand offset. Even an unperturbed hand-off left the pin tip an estimated median of
\tOneStaticTipMed\,mm from where the nominal grasp puts it, more than the clearance, and the larger this tip
offset, the more likely the nominal twin was to fail (area under the ROC curve \tOneTAuc). On the hex task, unperturbed
hand-offs left an estimated in-hand roll of \rollHigh$^\circ$ or more in half of the episodes with real images or the
nominal twin.

\subsection{Mechanism: Does the Policy Act on the Drawn Grasp?}\label{sec:mech}
\begin{figure}[t]
\centering
\includegraphics[width=\columnwidth]{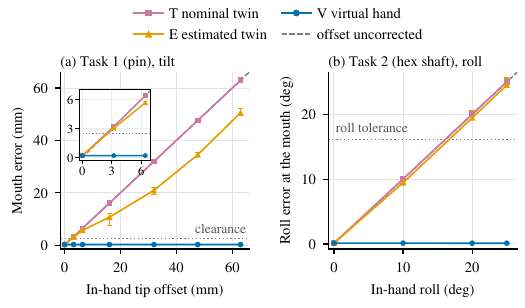}
\caption{Response of the $\pi_{0.5}$ policy to an in-hand offset, in simulation with exact estimates; only E shows the
policy the offset (T and V show a nominal grasp; T lies on the dashed line). Mouth error: horizontal distance of the tip
from the socket axis when it first comes within 2\,mm of the socket top. Each point has \simLevelN{} episodes (\simZeroN{} at
0$^\circ$); medians with interquartile ranges
over the episodes that reached the mouth. (a)~Pin task, tilt about the closing axis (1$^\circ$ is \pinTipPerDeg\,mm at
the tip): mouth error against the tip offset that the tilt causes; the inset enlarges 1 and 2$^\circ$. At 10, 15
and 20$^\circ$, E reached the mouth in \simMechEReachTenPct, \simMechEReachFifteenPct{} and \simMechEReachTwentyPct\% of its
episodes. (b)~Hex task,
roll about the shaft axis: roll error at the mouth.}
\label{fig:mech}
\end{figure}

For Q2, the policy leaves most of an in-hand offset uncorrected even when the estimated twin draws the part at its
true pose (Fig.~\ref{fig:mech}). We test this in simulation, where every estimate equals the true pose, and set the
offset as a tilt of the pin about the closing axis or a roll of the hex about the shaft axis. On the pin task the policy
removed only \simEFracOne{} and \simEFracTwo\% of tip offsets of \pinTipPerDeg{} and \simTipTwo\,mm, both already larger
than the clearance. For larger offsets its correction levelled off at \simECorrLo--\simECorrHi\,mm, and it failed in every
episode at tilts from 5 to 20$^\circ$. On the hex task it removed at most \simTwoEFracMax\% of the
in-hand roll. In the training data the gripper and the part move rigidly together, so either pose predicts the expert's
action. The policy relies mainly on the gripper, a form of causal confusion~\cite{dehaan2019causal}, so it moves the
gripper largely as if the part were held at the nominal grasp.

\subsection{Real Robot: Virtual Hand}\label{sec:realvh}
\begin{table}[t]
\centering
\caption{Real-robot success rate of V with a perturbed grasp.}
\label{tab:real_pert}
\footnotesize
\setlength{\tabcolsep}{4pt}
\begin{tabular}{@{}l@{\hspace{6pt}}ccc@{\hspace{10pt}}c@{}}
\toprule
 & \multicolumn{3}{c}{Pin, tilt} & Hex, roll \\
\cmidrule(r{5pt}){2-4}\cmidrule(l{0pt}){5-5}
 & $\pm15^\circ$ & $\pm20^\circ$ & All & $\pm25^\circ$ \\
\midrule
V + $\pi_{0.5}$ & 95\% & 85\% & 90\% & 87.5\% \\
V + ACT & 95\% & 80\% & 87.5\% & -- \\
\bottomrule
\end{tabular}
\par\vspace{3pt}\parbox{\columnwidth}{\footnotesize V: virtual hand. R, T and E failed in every real pilot trial with a perturbed grasp, so only V was run formally and T and E are compared in simulation (Fig.~\ref{fig:sim}). The hand-off grasped the part at a commanded tilt about the closing axis (pin) or roll about the shaft axis (hex), half of the episodes with each sign; 20 episodes per pin tilt, 40 per policy and task. Magnitudes estimated at the first start: \mbox{11--24$^\circ$} (pin, $\pi_{0.5}$), \mbox{10--22$^\circ$} (pin, ACT) and \mbox{19--28$^\circ$} (hex). Both policies ran the same pin placements, tilts and seeds.}
\end{table}

\begin{figure}[t]
\centering
\includegraphics[width=\columnwidth]{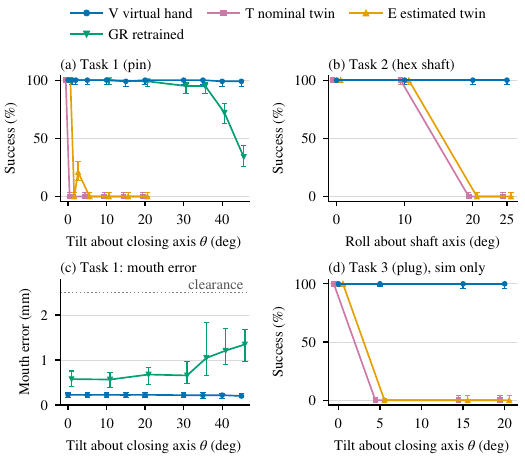}
\caption{Simulation sweeps over the in-hand offset, with exact estimates at 2.5\,mm clearance. Success with Wilson 95\%
intervals~\cite{wilson1927probable}; \simLevelN{} episodes per point (\simZeroN{} at 0$^\circ$, and at 5$^\circ$ for the plug), points offset sideways for legibility. GR (pin task only) is retrained with the grasp randomized per episode: tilt within $\pm\grTiltRange^\circ$,
shift within $\pm\grLatRange$\,mm along $x$ and $\pm\grAxRange$\,mm along $z$. (c)~Mouth error
as in Fig.~\ref{fig:mech}.}
\label{fig:sim}
\end{figure}

For Q3, the virtual hand recovered the in-hand offset on the robot, including offsets many times larger than the
clearance (Tables~\ref{tab:real} and~\ref{tab:real_pert}). In the unperturbed episodes it succeeded in
\vStaticPct\%, against \eStaticPct\% with the estimated twin. It also inserted parts held far from the nominal grasp. In the
perturbed episodes, the hand-off grasped the pin at a commanded tilt of $\pm15$ or $\pm20^\circ$ and the hex at a
commanded roll of $\pm25^\circ$. Only the virtual hand was run, because the other conditions carry most of the in-hand
offset into the socket, and in simulation neither T nor E seated a pin at any tested tilt from 5 to 20$^\circ$ or a hex shaft at rolls of 20 or 25$^\circ$
(Sec.~\ref{sec:mech}, Fig.~\ref{fig:sim}). The virtual hand succeeded in \vPertPct\% of these episodes, at
estimated tip offsets of up to \tOnePertVTipMax\,mm on the pin task, more than \tOnePertTipTimes{} times the clearance,
and at estimated in-hand rolls of up to \tTwoPertVRollMax$^\circ$ on the hex task, well beyond the
$\pm\hexRollTol^\circ$ tolerance of the recess. By the estimates, every hex episode with the virtual hand ended
within \tTwoVStopRollBound$^\circ$ of the socket yaw. All but one of the failures were contact
stops, triggered when the contact force exceeded 20\,N.

A second policy, ACT, shows the same pattern on the pin task. With it, the virtual hand succeeded in every
unperturbed episode, against \actStaticEPct\% with the estimated twin and none with real images, and in \actPertPct\% of
the perturbed episodes, against \piPertPinPct\% with $\pi_{0.5}$ on the same episodes.

\subsection{Simulation: Large Offsets and Grasp Randomization}\label{sec:sim}

\begin{table}[t]
\centering
\caption{Ablation in simulation: action map without the redrawn arm.}
\label{tab:sim_ablation}
\setlength{\tabcolsep}{2.6pt}
\footnotesize
\begin{tabular}{@{}lcc>{\columncolor[gray]{0.88}}c}
\toprule
$\theta$ & \begin{tabular}[b]{@{}c@{}}Real arm drawn,\\part at nominal grasp\end{tabular} & \begin{tabular}[b]{@{}c@{}}Real arm drawn,\\part at true pose\end{tabular} & \textbf{\begin{tabular}[b]{@{}c@{}}(V) Virtual\\hand\end{tabular}} \\
\midrule
5$^\circ$ (16\,mm) & 0\% (16.0) & 0\% (9.54) & \textbf{100\% (0.22)} \\
10$^\circ$ (32\,mm) & 0\% (32.0) & 0\% (20.6) & \textbf{100\% (0.21)} \\
15$^\circ$ (48\,mm) & 0\% (47.6) & 0\% (34.5) & \textbf{99\% (0.22)} \\
20$^\circ$ (63\,mm) & 0\% (63.0) & 0\% (51.2) & \textbf{100\% (0.21)} \\
All & 0\% & 0\% & \textbf{99.8\%} \\
\bottomrule
\end{tabular}
\par\vspace{3pt}\parbox{\columnwidth}{\footnotesize Pin task, exact estimates and 2.5\,mm clearance; all columns use V's start pose, reference frame and action map and differ only in what the twin draws. Cells: success rate and, in parentheses, the median mouth error (mm) over the episodes that reached the mouth. $\theta$: tilt about the closing axis, with the tip offset it causes; 100 episodes per tilt, from 50 scenes, each at $\pm\theta$.}
\end{table}

In simulation, where the tilt can be set freely, the virtual hand stayed precise up to the largest tilt tested,
\simMaxTilt$^\circ$ (Fig.~\ref{fig:sim}). It succeeded in \simOneVPct\% of the pin episodes, with a median mouth error near
\simOneVMouthNear\,mm at every tilt, and in every hex and plug episode.

This recovery depends on the redrawn arm, and mapping the actions alone is not enough (Table~\ref{tab:sim_ablation}).
With the virtual hand's start pose, reference frame and action map \eqref{eq:act}, but with the real arm drawn, the
policy failed in every episode, whether the part was drawn at the nominal grasp or at its true pose. Its mouth error stayed about as large as with the nominal or the estimated twin, which have no action map. The
policy closes the loop on the arm it sees, so it steers that arm to the goal it would choose without the map. With the
arm redrawn, the virtual hand succeeded in \simAblVPct\% of the episodes.

For the comparison with grasp randomization in Q3, a policy retrained with randomized grasps (GR) was less precise than the
virtual hand at every tilt, and its success rate dropped beyond its training range (Fig.~\ref{fig:sim}). GR uses the
pin-task recipe and training budget on a new data set of similar size, in which the grasp is randomized in every episode
with tilts within $\pm\grTiltRange^\circ$, as in grasp randomization for insertion~\cite{diaz2025auginsert}. GR's tilt
range matches the one the estimator was trained on. Like the estimated twin, GR sees the twin drawn at the true grasp,
and retraining makes it grasp-aware. On the robot, GR and the virtual hand would rely on the same twin and the same
grasp estimate, so we compare the two in simulation, with exact estimates and the mouth error measured at the true tip. With the tilt drawn
uniformly within its training range, GR succeeded in \simGrUniformPct\% of the episodes, but at each tested
tilt in that range its median mouth error was two and a half to three times the virtual hand's. Beyond the range its success rate fell
to \simGrFortyPct\% and \simGrFortyFivePct\% at 40 and 45$^\circ$. Retraining also needs a new data
set and a training run for every task.

\section{Limitations}\label{sec:limits}
The virtual hand relies on the grasp and socket estimates, and their accuracy on the robot was not measured directly:
the errors in Sec.~\ref{sec:est} were measured on renders. The grasp is estimated before the policy starts and then held
fixed, so slip during contact is not corrected. Every new part needs a twin model and an estimator trained on its
renders. The comparison with retraining was made only in simulation.

\section{Conclusion}
In simulation, a $\pi_{0.5}$ policy trained with one nominal grasp mainly aimed the gripper, not the part, and left most
of an in-hand offset uncorrected even when a twin drew the part at its exact pose. The virtual hand therefore redraws
the arm at the nominal grasp and maps the actions to the real arm through the estimated grasp, so the policy becomes
grasp-equivariant without retraining. On the real robot with 2.5\,mm radial clearance, the virtual hand succeeded in
\vAllPct\% of the episodes with $\pi_{0.5}$ and in \actAllPct\% of the pin-task episodes with ACT, including
in-hand offsets many times the clearance. In simulation with exact estimates, it stayed precise up to a
\simMaxTilt$^\circ$ in-hand tilt. Re-estimating the grasp during the episode and testing tighter clearances are the
next steps.

\bibliographystyle{IEEEtran}
\bibliography{refs}

\end{document}